\documentclass[acmsmall,screen,nonacm]{acmart}
\usepackage{amsmath}
\usepackage{multirow}
\usepackage{algorithm}
\usepackage{algorithmic}
\usepackage{placeins}
\definecolor{NoiseError}{HTML}{A62F2F}
\definecolor{NoiseImprovement}{HTML}{245F8D}
\newcommand{\noiseref}[1]{\textcolor{NoiseError}{#1}}
\newcommand{\improvedref}[1]{\textcolor{NoiseImprovement}{#1}}
\newcommand{\casequote}[1]{\textquotedblleft{}#1\textquotedblright{}}
\newlength{\casecolumn}
\newcommand{\vectormu}{\ifdefined\symbfit\symbfit{\mu}\else\boldsymbol{\mu}\fi}

\begin{document}
\setlength{\emergencystretch}{2em}

\title[Noise-tolerant Interest-Chain Distillation for Recommendation]{%
\texorpdfstring{\fontsize{13.5}{16}\selectfont
Noise-tolerant Interest-Chain Distillation from Heterogeneous\\
Evidence for LLM-based Recommendation Systems}{Noise-tolerant Interest-Chain Distillation from Heterogeneous Evidence for LLM-based Recommendation Systems}}

\author{Jing Gao}
\affiliation{%
  \institution{College of Computer Science, Beijing University of Technology}
  \department[1]{Beijing Key Laboratory of Data Intelligence and Construction Simulation}
  \city{Beijing}
  \country{China}}

\author{Zhi Cai}
\affiliation{%
  \institution{College of Computer Science, Beijing University of Technology}
  \department[1]{Beijing Key Laboratory of Data Intelligence and Construction Simulation}
  \city{Beijing}
  \country{China}}

\author{Ji-ao Zhang}
\affiliation{%
  \institution{College of Computer Science, Beijing University of Technology}
  \department[1]{Beijing Key Laboratory of Data Intelligence and Construction Simulation}
  \city{Beijing}
  \country{China}}

\author{Fangyuan Luo}
\affiliation{%
  \institution{College of Computer Science, Beijing University of Technology}
  \city{Beijing}
  \country{China}}

\author{Heng Deng}
\affiliation{%
  \institution{School of Information Science and Technology, Beijing University of Technology}
  \city{Beijing}
  \country{China}}
  
\author{Fuzhen Li}
\affiliation{%
  \institution{HUJING Digital Media \& Entertainment, Alibaba Group}
  \city{Beijing}
  \country{China}}

\author{Zhixiang Yang}
\affiliation{%
  \institution{Ant Group}
  \city{Beijing}
  \country{China}}

\author{Youru Li}
\correspondingauthor
\email{liyouru@bjut.edu.cn}
\affiliation{%
  \institution{College of Computer Science, Beijing University of Technology}
  \department[1]{Beijing Key Laboratory of Data Intelligence and Construction Simulation}
  \city{Beijing}
  \country{China}}

\renewcommand{\shortauthors}{Gao et al.}

\begin{abstract}
Large language models (LLMs) have shown remarkable potential in recommendation through explicit reasoning over user behaviors. Meanwhile, accurately capturing the evolution of user interests remains challenging, as heterogeneous interactions may obscure stage-specific preferences, and evidence supporting individual interest states does not necessarily justify their transitions. To address these issues, we propose a noise-tolerant interest-chain distillation framework for LLM-based recommendation systems. Specifically, a Heterogeneous Evidence Profiling method is developed to organize interaction histories into temporal stages by jointly considering temporal, semantic, and feedback cues. Furthermore, a Noise-tolerant Interest-Chain Distillation method is proposed to decouple stage-specific interest inference from inter-stage evolution reasoning, while employing recommendation-guided assessment and uncertainty-aware local refinement to obtain reliable interest chains. Moreover, a Lightweight Interest-Chain Reasoning module is designed to distill the teacher LLM's reasoning capabilities into compact state and edge generators, enabling efficient interest-chain generation without repeated teacher reasoning. Extensive experiments and further analyses on MovieLens-1M and Amazon-Book demonstrate consistent improvements over existing competitive baselines.
The code is available at \url{https://github.com/J-Gao-22/NICD}.
\end{abstract}


\maketitle

\section{Introduction}

Recommender systems (RS) are widely deployed across
e-commerce, multimedia platforms, and social media to
alleviate information overload and facilitate personalized
content discovery. RS provide personalized services by modeling user behavior to uncover the diverse preferences underlying user interactions \cite{kang2018sasrec,sun2019bert4rec,zhou2019dien}. With rich semantic knowledge and reasoning capabilities, large language models (LLMs) offer new opportunities for interpreting user behavior and inferring latent preferences, attracting increasing attention in recommendation research \cite{geng2022p5,bao2023tallrec,zhang2025collm,lin2025llmrecSurvey,xi2024kar,ren2024rlmrec}.

Recent studies have introduced explicit reasoning mechanisms, such as Chain-of-Thought (CoT), into recommendation to infer user preferences from historical interactions and support recommendation decisions \cite{wei2022cot,tsai2024reasoning,liu2025cotrec,yu2026thinkrec}. However, understanding user preferences requires not only identifying underlying interests, but also capturing how these interests evolve over time. Previous research has investigated the evolution of dynamic interest and stage-wise temporal representations \cite{zhou2019dien,cai2025diln,cheng2026stage}. More recent approaches organize long-term interaction histories into behavior segments and leverage LLMs to infer stage-specific interests and preference changes \cite{shan2027liber,xia2025hitlbm}. Within this line of research, cascaded interest inference, representation fusion, and candidate-based quality scoring have been explored to improve long-term interest modeling \cite{shan2027liber,xia2025hitlbm}. Related research also explores retrieval-enhanced comprehension of lifelong histories and hierarchical behavioral memories \cite{lin2024rella,yu2026memweaver}. These studies provide a valuable foundation for understanding the temporal evolution of user interests.

\begin{figure}[!t]
    \centering
    \includegraphics[width=\linewidth,trim=1bp 12bp 14bp 7bp,clip]{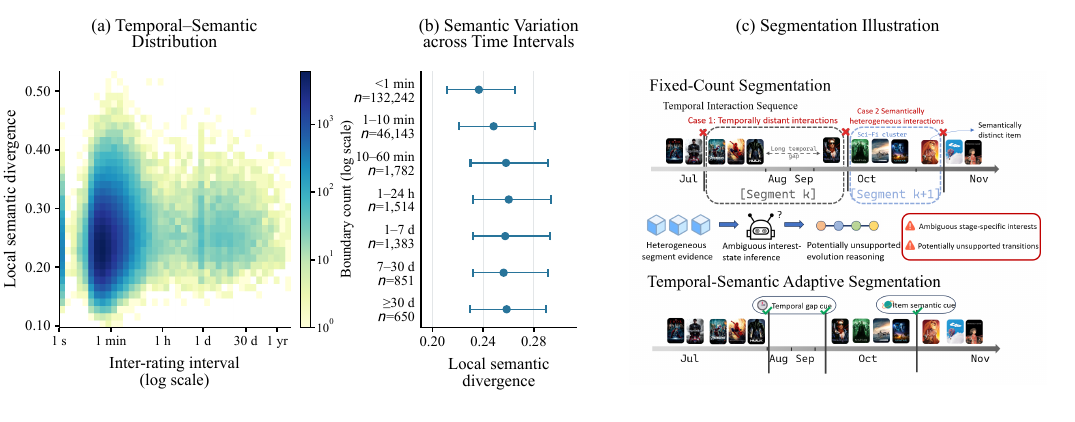}
    \caption{
        Temporal--semantic heterogeneity and its implications
        for evidence organization.
        (a) Joint distribution of inter-rating intervals and
        local semantic divergence on ML-1M.
        (b) Median semantic divergence and interquartile ranges
        within interval groups; $n$ denotes the number of
        candidate boundary positions.
        (c) Illustrative limitations of fixed-count segmentation
        and evidence organization using temporal and semantic cues.
    }
    \label{fig:intro_motivation}
    \Description{The heatmap and interval summaries show wide variation in local semantic divergence at similar time gaps. The example timeline contrasts fixed-count and adaptive segmentation.}
\end{figure}

A key challenge is how to organize heterogeneous interactions
into stages that support reliable interest evolution reasoning. As shown in Fig.~\ref{fig:intro_motivation}(a) and (b),
our analysis on MovieLens-1M reveals unevenly distributed
rating-time intervals and substantial semantic variation within
similar temporal ranges. Despite a weak positive association
between temporal gaps and local semantic divergence
(Spearman's $\rho=0.132$), temporal proximity alone cannot
adequately characterize the semantic structure of user histories.
Such temporal--semantic heterogeneity poses challenges for
existing stage-wise approaches, which often rely on predefined
interaction counts or temporal windows to organize user histories
\cite{cheng2026stage,shan2027liber,xia2025hitlbm}.
Although these strategies facilitate long-sequence modeling,
their boundaries may overlook meaningful temporal and semantic
patterns. As illustrated in Fig.~\ref{fig:intro_motivation}(c),
fixed-count segmentation may group temporally distant interactions
into the same segment (Case 1) or combine semantically
heterogeneous behaviors (Case 2). These boundaries shape the
evidence available for inferring stage-specific interests and
their evolution. Even within a stage, the same user may give opposite
feedback to semantically similar items. Extensive histories offer more opportunities to observe
recurring interests. Yet when timing, item semantics, and feedback
give conflicting cues, the recurrence of an attribute
can be a poor indicator of the user's preference for it.
Jointly considering temporal, semantic, and feedback cues
can help organize more coherent local evidence, but segmentation
alone does not establish interest transitions. Even when two
stage-specific states are individually supported, their
differences may reflect coexisting preferences rather than
a shift from one to the other. This calls for structured interest
chains that explicitly distinguish stage-specific states from
cross-stage evolution edges and ground both in behavioral evidence.

Learning to construct such chains is challenging because
interaction histories lack explicit annotations of interest
states and their evolution. Even within a stage, heterogeneous
evidence may support several interpretations. An LLM may
misattribute feedback, overgeneralize recurring attributes,
or infer unsupported transitions. If retained in teacher
chains, these errors can introduce noise into the supervision
used for distillation. Powerful LLMs offer a means of generating
reasoning supervision for recommendation
\cite{tsai2024reasoning,yu2026thinkrec,bismay2025reasoningrec},
but their outputs require quality control before distillation.
Prior work has examined the coherence and faithfulness of
recommendation reasoning \cite{tsai2024reasoning} and the
predictive utility of candidate interests \cite{xia2025hitlbm}.
Building on prior work on rationale supervision and recommendation
distillation \cite{hsieh2023step,xu2025slmrec}, we use behavioral
evidence to constrain the content of teacher-generated chains
and recommendation performance to distinguish among plausible
interpretations of the same history.

To address these challenges, we propose Noise-tolerant
Interest-Chain Distillation (NICD),
an evidence-grounded framework for structured interest
evolution reasoning in sequential recommendation.
We organize interactions into stages using temporal,
semantic, and feedback cues. A 72B teacher LLM independently
generates evidence-constrained interest-state candidates
for each stage, then infers evolution edges from selected
adjacent states and their supporting evidence to characterize
the persistence, emergence, and fading of preference cues.
Recommendation-guided assessment and uncertainty-aware
local repair refine these chains, first trying alternative
edge nodes, then replacing states and regenerating adjacent
edges when necessary. Accepted chains supervise lightweight
state and edge generators for efficient interest-chain
construction during recommendation training and inference.
The main contributions are summarized as follows:
\begin{itemize}

\item \textbf{Heterogeneous Evidence Profiling.}
Building on our empirical observation of temporal--semantic
heterogeneity in user interactions, we develop an adaptive
segmentation strategy that integrates temporal, semantic,
and feedback cues to organize interaction histories into
stage-specific evidence.

\item \textbf{Noise-tolerant Interest-Chain Distillation.}
When evidence within a stage is heterogeneous, misattributed
feedback can distort inferred preferences and suggest
spurious changes across stages. To limit the propagation
of these errors, we infer states and evolution edges separately
and combine evidence-constrained generation, recommendation-guided
assessment, and uncertainty-aware local repair to select
chains for distillation.

\item \textbf{Lightweight Interest-Chain Reasoning.}
The lightweight generators construct multi-stage interest chains for recommendation training and inference without repeating teacher reasoning or local repair.

\end{itemize}

\section{Related Work}
\label{sec:related_work}

\subsection{User Interest Modeling}

User interest modeling learns preference information from
historical interactions. Matrix factorization represents
user--item associations through latent factors~\cite{koren2009mf},
while LightGCN aggregates collaborative signals over the
interaction graph~\cite{he2020lightgcn}. Sequential approaches
additionally model interaction order through recurrent and
convolutional architectures~\cite{hidasi2016gru4rec,tang2018caser}
or attention mechanisms. SASRec learns sequential dependencies
through self-attention~\cite{kang2018sasrec}, whereas BERT4Rec
uses bidirectional context modeling~\cite{sun2019bert4rec}.
gSASRec revisits the training objective to reduce overconfidence
associated with negative sampling~\cite{petrov2023gsasrec}.
Further studies incorporate temporal intervals and contrastive
objectives to improve sequence
representations~\cite{li2020tisasrec,xie2022cl4srec,chen2022iclrec}.

Beyond sequence encoding, research has examined how interests
develop across historical interactions. DIEN models interest
evolution with respect to target items~\cite{zhou2019dien},
while DILN considers interest development through emergence,
stability, and decline~\cite{cai2025diln}. Stage-wise news
recommendation further models temporal preference patterns
using partitioned interaction subgraphs~\cite{cheng2026stage}.
These studies establish the relevance of temporal context
and changing preferences, primarily through learned
representations. NICD investigates complementary textual
representations that distinguish stage-specific interests
from their cross-stage evolution and associate both with
behavioral evidence.

\subsection{LLM-Based Recommendation}

LLMs support recommendation through task adaptation,
collaborative integration, and knowledge augmentation.
P5 formulates recommendation as text-to-text
prediction~\cite{geng2022p5}. TALLRec adapts LLMs through
recommendation instruction tuning~\cite{bao2023tallrec},
while CoLLM incorporates collaborative embeddings to combine
interaction-based signals with language
representations~\cite{zhang2025collm}. These approaches
illustrate two important ways of adapting LLMs to
personalized prediction: learning from recommendation
instructions and integrating collaborative information.
Related studies explore collaborative-semantic alignment
and hybrid prompting~\cite{zheng2024lcrec,liao2024llara},
as well as LLM-derived knowledge for preference augmentation,
representation learning, and item-relation
modeling~\cite{xi2024kar,ren2024rlmrec,yang2024lrd}.

Another line of work improves the organization and
interpretation of historical behaviors. ReLLa and ReLLaX
use retrieval-enhanced history
comprehension~\cite{lin2024rella,shan2025rellax}, while
MemWeaver organizes interactions into hierarchical memories
for personalized generation~\cite{yu2026memweaver}.
LIBER combines history partitioning, cascaded interest
inference, and interest fusion~\cite{shan2027liber}.
HiT-LBM further employs candidate search and process rating
to model interests across behavior chunks, followed by
temporal fusion~\cite{xia2025hitlbm}. These approaches
provide relevant foundations for historical evidence
organization and interest extraction. NICD focuses on
stage-local evidence organization and the separate generation
of interest states and evidence-conditioned evolution edges.

\subsection{Reasoning-Based Recommendation}

Chain-of-Thought prompting elicits intermediate reasoning
steps before a final prediction~\cite{wei2022cot}.
Building on explicit reasoning supervision, ThinkRec
uses synthetic reasoning traces to train recommendation
models and combines them with instance-wise expert
fusion~\cite{yu2026thinkrec}.
ThinkRec therefore provides a relevant reference for
examining explicit reasoning in LLM-based recommendation.
RE2 also investigates recommendation reasoning through
supervised imitation and reinforcement
learning~\cite{chen2026re2}. NICD focuses on history-conditioned
interest reasoning: its state and edge generators construct
chains without the current target item, while target
information is used for downstream recommendation and
offline teacher-chain assessment.

Beyond prediction, prior studies examine reasoning quality
through faithfulness assessment, consistency filtering,
and reflective feedback~\cite{tsai2024reasoning,xing2026reg4rec,
wang2025re2llm}. Interest-evolution chains and their evaluation
have also been explored in the OneReason technical
report~\cite{onerec2026onereason}. Teacher-generated explanations
and rationale supervision provide foundations for transferring
reasoning capabilities to smaller
models~\cite{bismay2025reasoningrec,hsieh2023step}.
Related work studies generated-rationale
self-training~\cite{zelikman2022star} and knowledge transfer
for recommendation~\cite{xu2025slmrec,zhang2025delrec}.
NICD builds on these directions by curating structured
interest chains as supervision for lightweight state and
edge generators. Evidence-constrained generation organizes
candidate interpretations, while recommendation-guided
selection and bounded local repair determine which chains
enter the supervision corpus.

\section{Methodology}
\label{sec:methodology}

NICD consists of two main components. Heterogeneous evidence
profiling (Fig.~\ref{fig:boundary_scoring}) organizes interactions
into stages using temporal, semantic, and feedback cues.
Noise-tolerant interest-chain distillation
(Fig.~\ref{fig:method_overview}) addresses ambiguity in interpreting
this evidence and transfers structured interest reasoning to
lightweight generators for recommendation.

\subsection{Problem Formulation}
\label{subsec:problem_formulation}

Let $u$ and $v$ denote a user and a target item, respectively. For brevity, we omit the prediction-point index from the history and its derived chain. Given the historical interactions available under the evaluation protocol at a prediction point, the user's history is represented as
\begin{equation}
\mathcal H_u=
\big[(i_1,\tau_1,f_1),\ldots,(i_n,\tau_n,f_n)\big],
\end{equation}
where $i_j$ denotes the interacted item,
$\tau_j$ is its timestamp, and
$f_j \in \{0,1\}$ represents binary feedback.
 Let $m_v$ denote the semantic profile of the target item and $y_{u,v}\in\{0,1\}$ its interaction label. We consider target-item feedback prediction, which aims to estimate the conditional probability of positive feedback:
\begin{equation}
P(y_{u,v}=1\mid\mathcal H_u,m_v).
\label{eq:prediction_task}
\end{equation}
The feedback label distinguishes positive from non-positive interactions under the dataset-specific protocol. A non-positive label does not necessarily indicate an explicit dislike.

To model evolving user preferences, we partition $\mathcal H_u$ into $K$ contiguous segments $\{\mathcal H_{u,k}\}_{k=1}^{K}$. From each segment, we infer an \emph{interest-state node} $s_{u,k}$ that summarizes the preference patterns supported by its interactions. An \emph{edge node} $z_{u,k}$ explicitly represents evidence-supported continuities and changes between adjacent interest states $s_{u,k}$ and $s_{u,k+1}$. The resulting structured interest chain is
\begin{equation}
\mathcal C_u=
\big(s_{u,1},z_{u,1},s_{u,2},\ldots,z_{u,K-1},s_{u,K}\big).
\label{eq:interest_chain}
\end{equation}
For $K=1$, the chain contains only a state node. State and edge generation condition on historical evidence, excluding the current target item and its label. Target information is used for recommendation and offline teacher-chain selection, but not as generator input.

\subsection{Heterogeneous Evidence Profiling}
\label{subsec:evidence_segmentation}

Temporal and semantic cues can suggest different boundaries. A long gap may separate similar items, while a short gap may span a change in topic. We combine both cues with the change in the proportion of positive feedback across adjacent windows to identify candidate boundaries. A boundary organizes the evidence for interest inference without implying a preference shift.

\begin{figure}[!t]
    \centering
    \includegraphics[width=.90\linewidth,trim=4bp 10bp 7bp 1bp,clip]{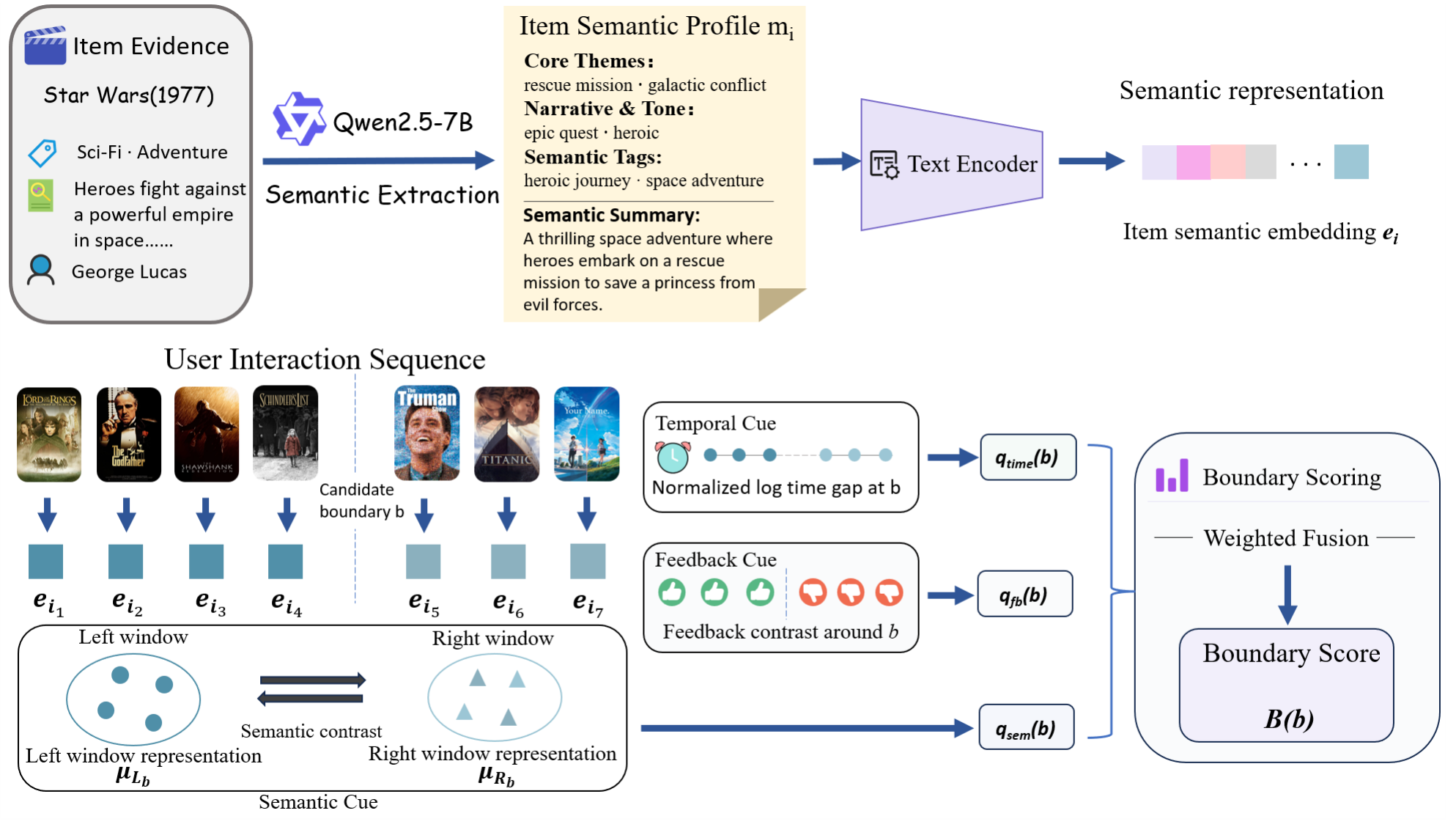}
    \caption{Evidence-aware history segmentation. Item semantic profiles provide textual evidence for interest inference, while their embeddings support semantic comparison. Temporal, semantic, and feedback cues are combined to score candidate boundaries and organize the history into contiguous segments.}
    \label{fig:boundary_scoring}
    \Description{Item profiles are encoded into vectors. A time gap, a local feedback contrast, and the semantic contrast between two windows jointly determine a boundary score.}
\end{figure}

\subsubsection{Semantic Profiles and Boundary Signals}

For each item $i$, we construct a semantic profile $m_i$ from its available metadata $x_i$ and obtain an embedding $\mathbf e_i$:
\begin{equation}
m_i=\operatorname{SemExtract}(x_i),\qquad
\mathbf e_i=\operatorname{Enc}(m_i).
\label{eq:item_semantics}
\end{equation}
The textual profile supplies interpretable evidence for subsequent LLM reasoning, whereas the embedding is used to compare behavioral contexts during segmentation.

As illustrated in Fig.~\ref{fig:boundary_scoring}, consider a candidate boundary $b$ between interactions $b$ and $b+1$. Let $L_b$ and $R_b$ be the index sets of the local interaction windows on its two sides, and let $\vectormu_{L_b}$ and $\vectormu_{R_b}$ denote the normalized mean item embeddings of the respective windows. We characterize a boundary using three signals:
\begin{align}
q_{\mathrm{sem}}(b)
&=\operatorname{clip}_{[0,1]}
\big(1-\vectormu_{L_b}^{\top}\vectormu_{R_b}\big),
\nonumber\\
q_{\mathrm{fb}}(b)
&=\left|
\frac{1}{|L_b|}\sum_{j\in L_b}f_j
-\frac{1}{|R_b|}\sum_{j\in R_b}f_j
\right|,
\nonumber\\
q_{\mathrm{time}}(b)
&=
\begin{cases}
g_b/g_{\max}, & g_{\max}>0,\\
0, & g_{\max}=0,
\end{cases}
\label{eq:segmentation_signals}
\end{align}
where $g_b=\log\!\big(1+\max(0,\tau_{b+1}-\tau_b)\big)$ and $g_{\max}$ is the maximum such gap score in the considered history. These signals capture semantic contrast, feedback contrast, and temporal separation, respectively. Their weighted combination defines the boundary score
\begin{equation}
B(b)=
\lambda_{\mathrm{sem}}q_{\mathrm{sem}}(b)
+\lambda_{\mathrm{fb}}q_{\mathrm{fb}}(b)
+\lambda_{\mathrm{time}}q_{\mathrm{time}}(b),
\label{eq:boundary_score}
\end{equation}
with nonnegative weights summing to one. A high score suggests a candidate boundary; it is not treated as proof of an actual change in the user's underlying preferences.

\subsubsection{Adaptive Segmentation and Evidence Assembly}

Boundary scores guide how evidence is partitioned, while segment-length constraints prevent overly fragmented or excessively long stages. For a feasible segment count $K\geq2$, let $\Omega_K$ be the set of valid boundary configurations satisfying chronological coverage and segment-length constraints. We select
\begin{equation}
\mathcal B_K^{*}
=
\arg\max_{\mathcal B\in\Omega_K}
\frac{1}{K-1}\sum_{b\in\mathcal B}B(b).
\label{eq:boundary_selection}
\end{equation}
For each feasible $K$, Eq.~\eqref{eq:boundary_selection} selects the boundary
configuration. The segment count is determined using
boundary-strength thresholds and length constraints. Histories with insufficient boundary evidence remain unsplit when length constraints permit.

\begin{figure}[!t]
    \centering
    \includegraphics[width=\linewidth,trim=3bp 0bp 4bp 5bp,clip]{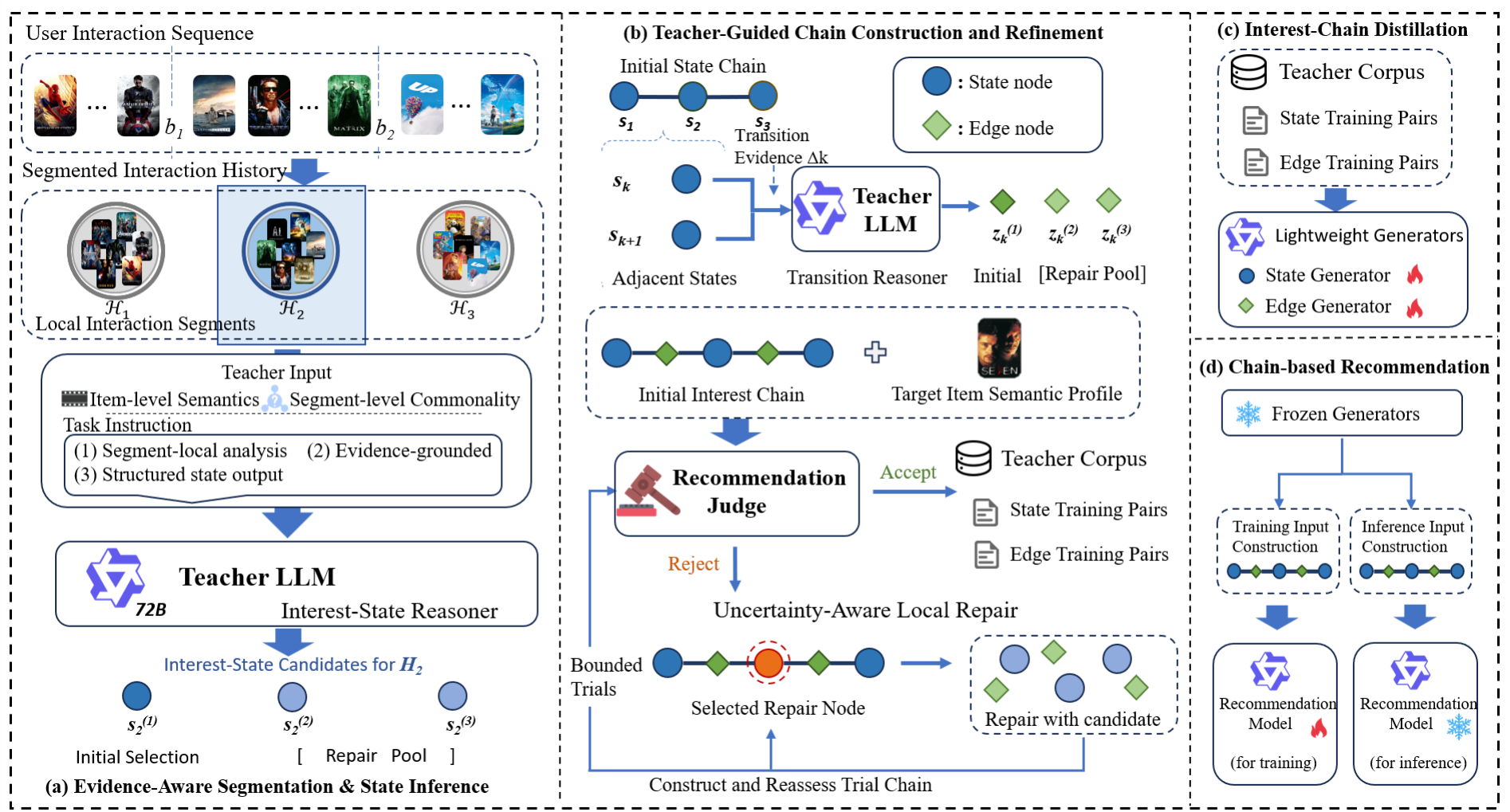}
    \caption{Overview of NICD. Circles and diamonds denote
interest states and evolution edges, respectively.
Teacher chains undergo recommendation-guided assessment
and bounded local repair; acceptance requires valid
outputs and an external match between judge predictions
and training labels. Accepted chains supervise lightweight
generators, frozen during downstream recommendation.
Flames and snowflakes indicate trainable and frozen models,
respectively.}
  \label{fig:method_overview}
    \Description{The teacher generates segment states and edges, tests the chain against a training target, and tries local repairs. Accepted chains train two generators that supply the downstream recommender.}
\end{figure}

Given the selected boundaries $0=b_0<\cdots<b_K=n$, each segment is $\mathcal H_{u,k}=\mathcal H_u[b_{k-1}+1:b_k]$. We construct its evidence package as
\begin{equation}
P_{u,k}=
\operatorname{Pack}\!\left(
\mathcal H_{u,k},
\{m_{i_j}\}_{j=b_{k-1}+1}^{b_k}
\right),
\label{eq:evidence_pack}
\end{equation}
where $P_{u,k}$ contains item semantics, observed feedback, and within-segment commonality and contrast cues. Two windows can have the same positive feedback rate even when similar items within each window receive opposite feedback. Retaining each item's feedback alongside its semantic profile lets the state generator distinguish evidence for a preference from counterexamples within the same stage.

\subsection{Noise-Tolerant Interest-Chain Distillation}
\label{subsec:structured_reasoning}

Even with item-level feedback, it can be unclear which attributes
of similar items matter to the user. Misattributing feedback
within a stage can distort the inferred preference and suggest
a spurious change across stages. We therefore infer states and
evolution edges separately and refine the resulting chains
before distillation (Fig.~\ref{fig:method_overview}).

\subsubsection{Evidence-Grounded Chain Construction}
The teacher first identifies which attributes each stage's
positive and non-positive examples support, then compares
adjacent stages for evidence of continuity and change.

\noindent\textbf{Stage-specific interest inference.}
Each state is inferred independently from stage-local
evidence to limit the propagation of earlier interpretation
errors. Since heterogeneous evidence may admit multiple
plausible summaries, we use $M_s$ evidence-oriented prompting
views to provide alternatives for subsequent refinement. For the $a$-th view, the teacher produces
\begin{equation}
s_{u,k}^{(a)}
=
\mathcal T_s(P_{u,k};\pi_s^{(a)}),
\qquad
\mathcal A^s_{u,k}
=
\{s_{u,k}^{(a)}\}_{a=1}^{M_s},
\label{eq:state_candidates}
\end{equation}
where $\pi_s^{(a)}$ instructs the teacher to ground
interest claims in the supplied stage-local evidence
and distinguish positive from non-positive feedback. Each state separates positive preference patterns from
non-positive feedback cues and associates them with
supporting semantic or item evidence. This structure is
intended to reduce feedback conflation and keep interest
summaries grounded in their supporting evidence. After output-validity checks, the candidate generated by the
designated default prompting view initializes each state node.
The remaining valid candidates form a pool of alternatives,
whose eligibility and ordering are determined during local repair.

\noindent\textbf{Cross-stage evolution reasoning.}
Differences between generated states may reflect variation
in their summaries rather than an actual preference shift.
We therefore infer edge nodes separately, using behavioral
support from both adjacent stages to constrain the
interpretation of change. For adjacent selected states, we construct a transition evidence comparison
\begin{equation}
\Delta_{u,k}
=
\operatorname{Compare}
\big(s_{u,k},s_{u,k+1};\mathcal E_{u,k}\big),
\label{eq:transition_evidence}
\end{equation}
where $\mathcal E_{u,k}$ summarizes behavioral support from the two
adjacent segments. During teacher-chain construction,
$\operatorname{Compare}$ combines this summary with semantic
cues extracted from the endpoint states to organize shared,
newly observed, and reduced-support cues, together with
feedback contrasts. The resulting comparison provides
structured evidence for edge inference.

The teacher generates edge-node candidates conditioned on the two endpoint states and their comparison:
\begin{equation}
z_{u,k}^{(a)}
=
\mathcal T_z
\big(s_{u,k},s_{u,k+1},\Delta_{u,k};\pi_z^{(a)}\big),
\label{eq:edge_candidates}
\end{equation}
where $\pi_z^{(a)}$ defines a transition-reasoning view. Edge nodes distinguish \emph{retained}, \emph{emerging}, and \emph{fading} cues in the available evidence. Emerging and fading refer to changes in observed support, not necessarily the creation or disappearance of a preference. The initial states and edges form $\mathcal C_u^{(0)}$, with alternatives retained for local repair.

\subsubsection{Recommendation-Guided Chain Refinement}
\label{subsec:chain_refinement}

Several interpretations of the same history may be consistent
with the observed evidence yet differ in their usefulness for
recommendation. We assess candidate chains on the recommendation
task and explore local alternatives for rejected chains.

\noindent\textbf{Chain assessment.}
The judge evaluates whether a candidate chain supports the observed feedback on a training recommendation example. For an offline training example $d=(\mathcal H_u,v,y_d)$, the recommendation judge $\mathcal J$ predicts a binary answer from a candidate chain and the target item's semantic profile. An external controller compares this prediction with the observed training label:
\begin{equation}
\widehat y_d=\mathcal J(\mathcal C,m_v),\qquad
\operatorname{TaskPass}(\mathcal C;d)
=
\mathbb I[\widehat y_d=y_d].
\label{eq:task_pass}
\end{equation}
The judge does not receive $y_d$. A chain is accepted only if it satisfies output-validity constraints and predicts the observed label correctly, for either positive or non-positive feedback. This criterion measures task utility; it does not certify every intermediate interest statement.

\noindent\textbf{Uncertainty-aware local repair.}
A chain that fails recommendation-guided assessment does not
reveal which component, if any, caused the prediction error.
We therefore use generation uncertainty as a heuristic to
prioritize local repair trials under a bounded search budget.

For a generated node $\nu$, we combine three token-level uncertainty proxies: mean negative log-likelihood, an entropy approximation from available top-$k$ token probabilities, and the fraction of low-confidence generated tokens. After normalization within the relevant candidate reference pool, we calculate
\begin{equation}
U(\nu)
=
\alpha_N\widetilde{\mathrm{NLL}}(\nu)
+\alpha_H\widetilde H_{\mathrm{top}}(\nu)
+\alpha_L\widetilde{\mathrm{LowConf}}(\nu),
\label{eq:node_uncertainty}
\end{equation}
where the weights are nonnegative. This score is a heuristic for prioritizing repair, rather than a calibrated probability that the node is incorrect.
We rank nodes and replacements separately.
\begin{equation}
\operatorname{Priority}(\nu_k)=w_{\mathrm{rec}}(k)U(\nu_k),\qquad
\operatorname{Pref}(\nu_k^{(a)})=-U(\nu_k^{(a)}).
\label{eq:repair_ordering}
\end{equation}
Here $w_{\mathrm{rec}}(k)$ weights position $k$. In Algorithm~\ref{alg:chain_refinement},
$\operatorname{RankActions}_t$ orders nodes by decreasing priority,
then ranks eligible replacements within each node's repair pool
by decreasing preference (Eq.~\eqref{eq:repair_ordering}).
Each action pairs a node with a replacement. We retain only
the top candidate per state.

We first revise evolution edges while keeping states fixed.
If no edge trial succeeds, we replace a state and regenerate
its adjacent edges to match the updated endpoints.
Each trial starts from $\mathcal C^{(0)}$. In Fig.~\ref{fig:method_overview}(b),
\emph{Reject} triggers repair. We retain the first accepted chain.
Algorithm~\ref{alg:chain_refinement} returns \textsc{Reject} only if
all trials fail, yielding no supervision pairs.
We define
\begin{equation}
\operatorname{Accept}(\mathcal C,d)
=
\operatorname{Valid}(\mathcal C)
\land
\operatorname{TaskPass}(\mathcal C;d).
\end{equation}
Here, $\operatorname{Valid}$ checks output-format and
structural requirements.
\begin{algorithm}[!t]
\caption{Bounded Local Chain Repair}
\label{alg:chain_refinement}
\small
\renewcommand{\algorithmicrequire}{\textbf{Input:}}
\renewcommand{\algorithmicensure}{\textbf{Output:}}
\begin{algorithmic}[1]
\REQUIRE Training example $d=(\mathcal H_u,v,y_d)$;
         initial chain $\mathcal C^{(0)}$;
         eligible state/edge alternatives
         $\mathcal A^s,\mathcal A^z$;
         repair budgets $R_s,R_z$
\ENSURE Accepted chain $\mathcal C_d^*$ or \textsc{Reject}

\STATE \textbf{if} $\operatorname{Accept}(\mathcal C^{(0)},d)$ \textbf{then return} $\mathcal C^{(0)}$
\FOR{$t$ in $(z,s)$, in order}
  \STATE $Q\gets \operatorname{RankActions}_t(\mathcal C^{(0)},\mathcal A^t)$
  \FOR{$a\in\operatorname{First}(Q,R_t)$}
    \STATE $\mathcal C'\gets\operatorname{Replace}_t(\mathcal C^{(0)},a)$
    \STATE \textbf{if} $t=s$ \textbf{then} $\mathcal C'\gets\operatorname{RegenerateAdjacentEdges}(\mathcal C',a,\mathcal H_u)$
    \STATE \textbf{if} $\operatorname{Accept}(\mathcal C',d)$ \textbf{then return} $\mathcal C'$
  \ENDFOR
\ENDFOR
\STATE \textbf{return} \textsc{Reject}
\end{algorithmic}
\end{algorithm}

\subsubsection{Lightweight Interest-Chain Reasoning}
\label{subsec:distillation_recommendation}

To construct interest chains at scale without repeating teacher
assessment or repair, we distill the accepted chains into
separate state and edge generators.

\noindent\textbf{State and edge distillation.}
For each accepted chain $\mathcal C_d^*$, we extract two types of input--output pairs: local evidence to a selected state, and adjacent selected states with their transition evidence to a selected edge node. The resulting supervision collections are
\begin{align}
\mathcal D_s
&=
\big[(x^s_{d,k},s^*_{d,k})\big]_{d,k},
\nonumber\\
\mathcal D_z
&=
\big[(x^z_{d,k},z^*_{d,k})\big]_{d,k},
\label{eq:student_datasets}
\end{align}
where $x^s_{d,k}$ contains local evidence $P_{u,k}$, and $x^z_{d,k}$ contains the selected endpoint states and their transition evidence, each paired with its generation instruction. Teacher-chain selection is performed per training example
$d=(\mathcal H_u,v,y_d)$, using the target item and observed
label for offline assessment. Generator inputs contain only
historical evidence and generation instructions, so the
generators learn to construct chains without access to the
target item or its label.

We train a state generator $G_{\theta_s}$ and an edge generator $G_{\theta_z}$ using autoregressive supervision on the serialized teacher outputs. For $t\in\{s,z\}$, the objective is
\begin{equation}
\mathcal L_t
=
-\sum_{(x,o)\in\mathcal D_t}
\sum_{\ell=1}^{|o|}
\log p_{\theta_t}(o_\ell\mid x,o_{<\ell}).
\label{eq:generator_sft}
\end{equation}

\noindent\textbf{Chain-enhanced recommendation.}
With both generators frozen, we construct a chain for each available history. Specifically, $G_{\theta_s}$ generates a state from each segment's evidence, and $G_{\theta_z}$ infers edge nodes from adjacent generated states and the transition evidence available to the lightweight generation path. This yields a generated chain $\widehat{\mathcal C}_u$. The rendering function $\rho$ converts the structured chain
into a textual representation of stage-specific preferences
and cross-stage evolution cues. This representation is
combined with the target-item profile and auxiliary
recommendation inputs to form $x_d^{\mathrm{rec}}$.
Given the recommendation input $x_d^{\mathrm{rec}}$,
the downstream recommender $F_\psi$ uses the logit of the
answer token \texttt{Yes} as its score for positive feedback:
\begin{equation}
g_d = \ell_{\texttt{Yes}}(x_d^{\mathrm{rec}}),
\qquad
\widehat{p}_d = \sigma(g_d),
\label{eq:recommendation_prediction}
\end{equation}
where $\sigma$ is the sigmoid function. We train the
recommender using binary cross-entropy on this logit:
\begin{equation}
\begin{aligned}
\mathcal L_{\mathrm{rec}}
&= \frac{1}{|\mathcal D_{\mathrm{rec}}|}
   \sum_{d\in\mathcal D_{\mathrm{rec}}}
   \operatorname{BCE}_{\mathrm{logit}}(g_d,y_d),\\
\operatorname{BCE}_{\mathrm{logit}}(g,y)
&= -y\log\sigma(g)
   -(1-y)\log\!\bigl(1-\sigma(g)\bigr).
\end{aligned}
\label{eq:recommendation_loss}
\end{equation}
Only the downstream recommender's trainable parameters are updated in this stage; the interest-chain generators remain frozen. At inference time, the same history-based generation procedure constructs chain representations for target-item prediction, without using the target label for chain selection or repair.

\section{Experiments}
\label{sec:experiments}

We conduct extensive experiments to evaluate the effectiveness of our proposed framework and address the following research questions:

\noindent\textbf{RQ1: Overall Effectiveness.}
How does NICD compare with existing methods, and how does its within-user ranking vary with user activity and evidence heterogeneity?

\noindent\textbf{RQ2: Component Contributions.}
How do the key components contribute to recommendation performance?

\noindent\textbf{RQ3: Interest Modeling Quality.}
How effectively does our framework organize heterogeneous user behaviors and reason about interest states and their evolution?

\noindent\textbf{RQ4: Efficiency and Interpretability.}
How efficient is structured interest-chain construction, and what insights can the resulting chains provide?

\subsection{Experimental Setup}
\label{sec:experimental_setup}

\subsubsection{Datasets and Preprocessing}
We conduct experiments on two real-world recommendation datasets: MovieLens-1M (ML-1M)\footnote{\url{https://grouplens.org/datasets/movielens/1m/}} and Amazon-Book\footnote{\url{https://cseweb.ucsd.edu/~jmcauley/datasets/amazon_v2/}}. ML-1M contains timestamped movie ratings that reflect users' preferences for different movies. Amazon-Book is derived from the Books category of Amazon Review Data 2018 and provides user ratings, review timestamps, and book metadata. Both datasets contain temporal interaction records and item information, allowing us to investigate user preference evolution across different recommendation domains.

To preserve the temporal structure of user interactions, we adopt chronological data splits for both datasets. For ML-1M, we retain interactions within a fixed 20-month period, using the first 10 months for training and splitting the remaining 10 months equally into validation and test periods. For Amazon-Book, we select interactions from 2017, using the first 10 months for training and chronologically dividing the remaining interactions equally into validation and test sets. After matching book metadata and removing anomalous records, we apply a one-pass frequency filter based on user and item interaction counts, retaining interactions whose users and items each have more than 20 interactions in the pre-filtered subset. We convert explicit ratings into binary feedback.
For ML-1M, ratings above 3 are labeled as positive, and
the remaining ratings as non-positive.
For Amazon-Book, 5-star ratings are labeled as positive,
and ratings from 1 to 4 as non-positive. The statistics of the processed datasets are summarized in Table~\ref{tab:dataset_statistics}.

\begin{table}[t]
    \centering
    \caption{Statistics of the processed datasets.}
    \label{tab:dataset_statistics}
    \small
    \setlength{\tabcolsep}{3pt}
    \renewcommand{\arraystretch}{1.08}
    \begin{tabular*}{0.95\linewidth}
        {@{\extracolsep{\fill}}lrrrrr@{}}
        \toprule
        \textbf{Dataset} &
        \textbf{\#Users} &
        \textbf{\#Items} &
        \textbf{\#Train} &
        \textbf{\#Valid} &
        \textbf{\#Test} \\
        \midrule
        ML-1M & 838 & 3,255 & 33,891 & 10,401 & 7,331 \\
        Book & 22,966 & 34,153 & 666,152 & 56,402 & 56,403 \\
        \bottomrule
    \end{tabular*}
\end{table}

\subsubsection{Baselines}
To evaluate our framework comprehensively, we select seven representative baselines covering conventional recommendation and LLM-based recommendation methods.

\noindent\textbf{Conventional Recommendation Methods.}
We include four representative methods: MF \cite{koren2009mf}, LightGCN \cite{he2020lightgcn}, SASRec \cite{kang2018sasrec}, and gSASRec \cite{petrov2023gsasrec}. MF models user-item preferences through latent factor representations, while LightGCN captures collaborative relationships via simplified graph convolution. SASRec employs self-attention to model sequential dependencies in user interactions, and gSASRec extends it with generalized binary cross-entropy to mitigate overconfidence induced by negative sampling.

\noindent\textbf{LLM-based Recommendation Methods.}
We consider three representative approaches: TALLRec \cite{bao2023tallrec}, CoLLM \cite{zhang2025collm}, and ThinkRec \cite{yu2026thinkrec}. TALLRec aligns LLMs with recommendation tasks through instruction tuning. CoLLM incorporates collaborative embeddings into LLMs to enhance preference modeling. ThinkRec introduces explicit reasoning traces and an expert fusion mechanism to improve recommendation decisions. These methods provide comparisons across LLM adaptation, collaborative enhancement, and reasoning-based recommendation.

\subsubsection{Evaluation Metrics}
AUC measures how well a model distinguishes positive from
non-positive interactions across users. UAUC averages per-user
AUC over users with both feedback classes. For NDCG@5 and MAP@5,
we rank the observed targets of each user with at least two
test interactions by predicted score without additional negative sampling.
NDCG@5 discounts relevant items at lower ranks. MAP@5 averages
per-user average precision at cutoff five. For each user, we sum
precision at each positive hit in the top five and divide by the
total number of positives in that user's evaluation set, assigning
zero when there are no positives.

\subsubsection{Implementation Details}
We use gte-Qwen2-1.5B-instruct to obtain 1536-dimensional
item semantic representations. Qwen2.5-72B-Instruct-AWQ
serves as the teacher, and Qwen2.5-14B-Instruct serves as
the Recommendation Judge for task-based chain assessment.
The state and edge generators are independently fine-tuned
from Qwen2.5-7B-Instruct using LoRA, with a rank of 16,
a scaling factor of 32, and a dropout rate of 0.05.

For non-LLM baselines, we conduct grid search over
method-specific hyperparameters, including learning rate,
embedding size, and weight decay, selecting configurations
based on validation AUC. Other baseline-specific settings
follow the original studies. All LLM-based recommendation
methods, including ours, use Qwen2.5-7B-Instruct as the
backbone. We adopt AdamW and CoLLM's basic LoRA
configuration, with a rank of 8, a scaling factor of 16,
and a dropout rate of 0.05 applied to the query and value
projections. Training schedules and trainable modules
follow the respective methods.

All methods are evaluated on the same validation and test
target interactions. For our framework, 74 ML-1M and
125 Amazon-Book test samples without an available interest
chain use the standard recommendation input, retaining all
7,331 and 56,403 test samples, respectively.

\subsection{Overall Performance}
\label{sec:overall_performance}

To answer RQ1, we compare our framework with seven representative baselines on ML-1M and Book. The overall recommendation results are presented in Table~\ref{tab:overall_performance}.

\begin{table}[t]
    \centering
    \caption{Overall performance on ML-1M and Book. The best results are highlighted in bold, and the second-best results are underlined.}
    \label{tab:overall_performance}
    \small
    \setlength{\tabcolsep}{2pt}
    \renewcommand{\arraystretch}{1.08}
    \begin{tabular*}{\textwidth}
        {@{\extracolsep{\fill}}lcccccccc@{}}
        \toprule
        \multirow{2}{*}{\textbf{Methods}}
        & \multicolumn{4}{c}{\textbf{ML-1M}}
        & \multicolumn{4}{c}{\textbf{Book}} \\
        \cmidrule(lr){2-5}
        \cmidrule(lr){6-9}
        & \textbf{AUC} & \textbf{UAUC}
        & \textbf{NDCG@5} & \textbf{MAP@5}
        & \textbf{AUC} & \textbf{UAUC}
        & \textbf{NDCG@5} & \textbf{MAP@5} \\
        \midrule
        MF
        & 0.6408 & 0.6262 & 0.7449 & 0.4598
        & 0.6455 & 0.5338 & 0.7393 & 0.6478 \\
        LightGCN
        & 0.6220 & 0.6362 & 0.7463 & 0.4566
        & 0.5562 & 0.4855 & 0.7271 & 0.6343 \\
        SASRec
        & 0.6944 & \underline{0.6777}
        & 0.7589 & \underline{0.4736}
        & 0.6350 & 0.5577 & 0.7467 & 0.6564 \\
        gSASRec
        & 0.7026 & 0.6631 & \underline{0.7665} & 0.4674
        & 0.6374 & 0.5497 & 0.7443 & 0.6536 \\
        \midrule
        TALLRec
        & 0.7570 & 0.6553 & 0.7612 & 0.4637
        & 0.6981 & 0.5608 & \underline{0.7480} & 0.6521 \\
        CoLLM
        & 0.7726 & 0.6595 & 0.7564 & 0.4649
        & 0.7686 & 0.5589 & 0.7477 & 0.6550 \\
        ThinkRec
        & \textbf{0.7869} & 0.6648 & 0.7661 & 0.4706
        & \underline{0.7989} & \textbf{0.5813}
        & 0.7447 & \underline{0.6577} \\
        \midrule
        \textbf{NICD}
        & \underline{0.7814} & \textbf{0.6844}
        & \textbf{0.7738} & \textbf{0.4766}
        & \textbf{0.8164} & \underline{0.5623}
        & \textbf{0.7495} & \textbf{0.6592} \\
        \bottomrule
    \end{tabular*}
\end{table}

Several observations can be drawn from Table~\ref{tab:overall_performance}.

Among conventional recommendation methods, sequential models generally exhibit stronger performance than traditional collaborative filtering approaches. On ML-1M, gSASRec achieves the highest AUC and NDCG@5 among conventional baselines, while SASRec performs better in terms of UAUC and MAP@5. On Book, SASRec leads in three of the four metrics, demonstrating the effectiveness of modeling sequential dependencies in user interactions. In contrast, MF and LightGCN show relatively limited performance, suggesting that collaborative representations alone may not sufficiently capture the evolving preferences reflected in user behavior sequences.

LLM-based methods generally achieve stronger AUC performance across both datasets, indicating the potential of leveraging language models for recommendation. TALLRec improves recommendation performance through instruction tuning, while CoLLM further incorporates collaborative information and achieves competitive AUC results, particularly on Book. ThinkRec obtains the highest AUC among all baselines on both datasets, highlighting the potential benefits of incorporating explicit reasoning into recommendation. Nevertheless, these improvements are less consistent across user-level and top-ranked metrics, suggesting that stronger global discrimination does not necessarily translate into better personalized ranking performance.

NICD ranks first in six of the eight dataset--metric combinations.
On ML-1M, it improves UAUC and NDCG@5 by 0.99\% and 0.95\%,
respectively, over the strongest baseline for each metric.
On Book, NICD leads in AUC, NDCG@5, and MAP@5, with a relative
AUC gain of 2.19\%, while ThinkRec achieves the highest UAUC.
These results support the value of organizing behavioral evidence
into structured interest chains for recommendation.

We further examine how personalized ranking varies with user
activity and evidence heterogeneity. Book's larger user base
(Table~\ref{tab:dataset_statistics}) supports finer-grained subgroup
comparisons. We rank all Book test users by their total interaction
counts across training and validation. The least active quartile
accounts for 18.7\% of users eligible for UAUC but contributes
73.4\% of ThinkRec's overall UAUC lead over NICD. This gap narrows
as user activity increases.

Longer histories provide more evidence for preference inference,
but its usefulness also depends on how consistently it reflects
user interests. Interactions close in time may involve semantically
dissimilar items, and similar items may elicit conflicting feedback.
To examine how methods handle such heterogeneity when evidence
is abundant, we compare all eight methods under low and high
evidence heterogeneity within the most active quartile.

Temporal--semantic mismatch $M_u$ is the fraction of candidate
boundaries where a short gap coincides with high semantic contrast
or a long gap with low contrast. To compare users on a common
time scale, we use raw inter-interaction intervals and the
semantic contrast $q_{\mathrm{sem}}$ from Eq.~\eqref{eq:segmentation_signals}.
We define the two extremes of each signal by its bottom and top
quartiles on the validation set and require long gaps to be
positive. Feedback disagreement
$C_u$ is the fraction of pairs with opposite feedback among the
25\% most similar item pairs in the user's history, ranked by cosine
similarity. We average the validation percentile ranks of the two
rates, $H_u=(F_M(M_u)+F_C(C_u))/2$, and split highly active users
at the validation median of $H_u$, assigning ties to the high group.

\begin{figure}[t]
    \centering
    \includegraphics[width=\linewidth]{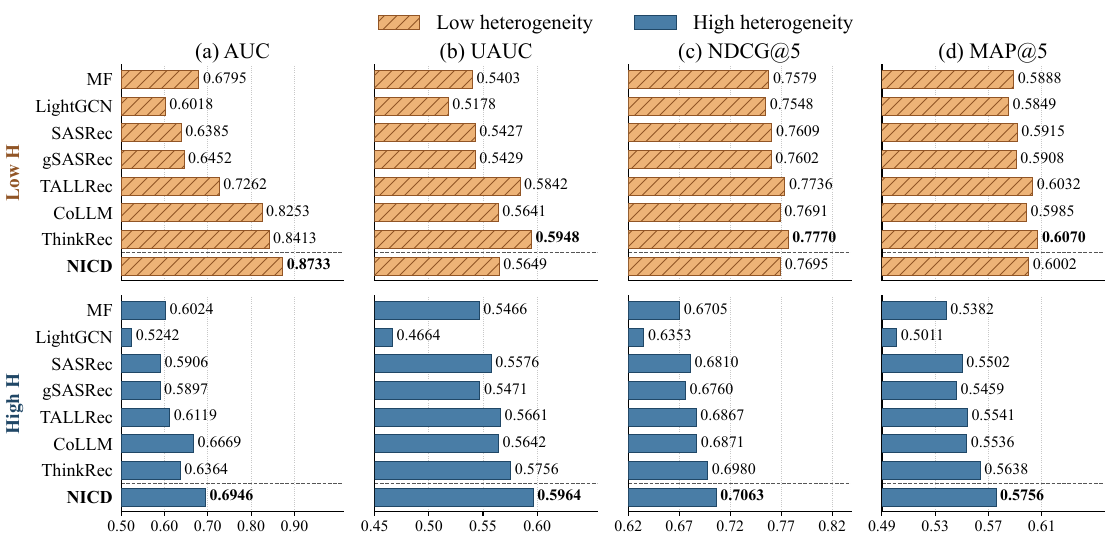}
    \caption{Performance among highly active Book users with low (top)
    and high (bottom) evidence heterogeneity. Each metric uses the same
    truncated axis for both groups. Bold values mark the best score
    for each metric within each group.}
    \label{fig:bookhh}
    \Description{NICD leads in AUC in both groups. ThinkRec leads in
    UAUC, NDCG@5, and MAP@5 under low heterogeneity, while NICD leads
    in these metrics under high heterogeneity.}
\end{figure}

As shown in Fig.~\ref{fig:bookhh}(a), NICD ranks first in AUC in both
groups. For UAUC, NDCG@5, and MAP@5 (Fig.~\ref{fig:bookhh}(b)--(d)),
ThinkRec and TALLRec outperform NICD under low heterogeneity.
Under high heterogeneity, NICD leads all seven baselines on all four metrics.

The reversal is most pronounced for UAUC. NICD trails ThinkRec by
2.99 percentage points in the low-heterogeneity group and leads by
2.08 points in the high-heterogeneity group (95\% paired bootstrap
CI across users $[0.07,4.10]$). The two margins differ by 5.07 points
(95\% CI $[1.89,8.30]$). These opposing margins largely offset each
other across highly active users.

Among highly active Book users, NICD's advantage in personalized ranking is clearest under high heterogeneity. When nearby interactions differ in topic or similar items receive opposite feedback, recurring attributes alone may be poor indicators of preference. Interpreting these attributes alongside feedback within each stage may help identify when they matter to the user.

\subsection{Ablation Study}
\label{sec:ablation_study}

To answer RQ2, we examine the contributions of adaptive
segmentation, multi-stage interest modeling, and
teacher-guided distillation on ML-1M.
We consider three variants:
(1) \textit{w/o Adaptive Segmentation} replaces adaptive
boundary selection with fixed-count segmentation, rebuilding
the teacher corpus and retraining the student generators;
(2) \textit{w/o Multi-stage Modeling} retains interest-state
inference but collapses each history into a single state
($K=1$), removing the multi-stage structure and evolution
edges; and
(3) \textit{w/o Chain Distillation} directly uses
Qwen2.5-7B-Instruct to generate states and edges without
teacher-corpus fine-tuning.
Table~\ref{tab:ablation_performance} reports the results.

\begin{table}[t]
    \centering
    \caption{Ablation results on ML-1M.}
    \label{tab:ablation_performance}
    \small
    \setlength{\tabcolsep}{5pt}
    \renewcommand{\arraystretch}{1.00}
    \begin{tabular*}{.84\linewidth}
        {@{\extracolsep{\fill}}lccc@{}}
        \toprule
        \textbf{Variant} &
        \textbf{AUC} &
        \textbf{UAUC} &
        \textbf{UAUC Drop (pp)} \\
        \midrule
        \textbf{NICD}
        & \textbf{0.7814}
        & \textbf{0.6844}
        & -- \\
        \midrule
        w/o Adaptive Segmentation
        & 0.7790 & 0.6576 & 2.68 \\
        w/o Multi-stage Modeling
        & 0.7619 & 0.6734 & 1.10 \\
        w/o Chain Distillation
        & 0.7718 & 0.6659 & 1.85 \\
        \bottomrule
     \end{tabular*}
    \par\vspace{-5pt}
\end{table}

\begin{figure}[t]
    \centering
    \small
    \setlength{\tabcolsep}{5pt}
    \renewcommand{\arraystretch}{1.08}
    \setlength{\casecolumn}{\dimexpr.5\linewidth-\tabcolsep\relax}
    \begin{tabular}{@{}p{\casecolumn}p{\casecolumn}@{}}
        \textbf{(a) Attribution and abstraction} & \hfill User 184, target 594, S1 \\
        \toprule
        \textbf{Without teacher distillation} & \textbf{With teacher distillation} \\
        \midrule
        \textbf{Positive interest} \enspace {\small (1 positive, 3 non-positive refs.)} &
        \textbf{Positive interest} \enspace {\small (3 positive refs.)} \\
        \casequote{\noiseref{Action and adventure with lighter elements}} &
        \casequote{\improvedref{Musical and comedy elements}} \\
        \textit{References.}
        \noiseref{The Man with the Golden Gun ($-$), \mbox{GoldenEye ($-$)}},
        Grease~($+$), \noiseref{Tomorrow Never Dies~($-$)} &
        \textit{References.}
        \improvedref{The Muppet Christmas Carol~($+$), Grease~($+$), Flashdance~($+$)} \\[3pt]
        \textbf{Non-positive cue} & \textbf{Non-positive cue} \\
        \casequote{\noiseref{\underline{Bomb-clock chase spectacle} \underline{and drama}}} &
        \casequote{\improvedref{\underline{High-intensity action} \underline{and James Bond-style plots}}} \\
        \textit{References.}
        The Man with the Golden Gun ($-$), \mbox{GoldenEye ($-$)},
        Swing Kids~($-$), Tomorrow Never Dies~($-$) &
        \textit{References.}
        The Man with the Golden Gun ($-$), \mbox{GoldenEye ($-$)},
        The Muppet~($-$), Tomorrow Never Dies~($-$) \\
        \bottomrule
    \end{tabular}

    \smallskip
    \begin{tabular}{@{}p{\casecolumn}p{\casecolumn}@{}}
        \textbf{(b) Semantic overgeneralization} & \hfill User 1120, target 1408, S2 \\
        \toprule
        \textbf{Without teacher distillation} & \textbf{With teacher distillation} \\
        \midrule
        \textbf{Non-positive cue} & \textbf{Non-positive cue} \\
        \casequote{\noiseref{\underline{Heavy plot elements and crime}} and light-hearted comedy} &
        \casequote{\improvedref{\underline{Romantic Comedies} \underline{and Certain Dramas}}} \\
        \midrule
        \multicolumn{2}{@{}p{\linewidth}@{}}{\textbf{Shared references and semantic cues}\newline
        \textit{Nurse Betty} ($-$) \enspace unconventional romance, romantic fantasy\newline
        \textit{Notting Hill} ($-$) \enspace comedy, romance, drama, charming comedy\newline
        \textit{Risky Business} ($-$) \enspace comedy, romance, teenager, night schemes} \\
        \bottomrule
    \end{tabular}
    \caption{Illustrative comparisons of interest inference
    with and without teacher distillation. Red highlights
    problematic references and wording. Blue marks the
    corresponding distilled outputs and positive references.
    Underlines compare the non-positive summaries.
    Item cues are excerpts from semantic profiles.
    $+$ and $-$ denote positive and non-positive feedback,
    respectively.}
    \label{fig:distillation_cases}
    \Description{For User 184, distillation separates positive musical and comedy evidence from non-positive action films. For User 1120, the same references yield a description centered on romantic comedy and drama.}
\end{figure}

\textbf{Impact of adaptive segmentation.}
Fixed-count segmentation reduces UAUC from 0.6844 to
0.6576, the largest UAUC drop among the three variants,
while AUC decreases only slightly from 0.7814 to 0.7790.
The larger change in UAUC suggests that within-user
preference discrimination is particularly sensitive to
how historical evidence is organized. This is consistent
with the temporal--semantic heterogeneity discussed in
the Introduction, where fixed-count boundaries may
obscure behavioral contexts relevant to stage-specific
interest inference. For example, a fixed window can pool
feedback across a long gap or a change in topic, altering
the evidence available to the state generator.

\textbf{Impact of multi-stage interest modeling.}
Collapsing each history into a single state reduces AUC
from 0.7814 to 0.7619 and UAUC from 0.6844 to 0.6734.
This variant compresses preferences from different stages
into one representation and removes cross-stage evolution
information. The results support the predictive value
of the multi-stage interest-chain representation.
In the full model, the lightweight generators can retain an
earlier preference alongside a more recent one and describe
how their support differs across stages.
We further examine the contribution of evolution edges
through the state-only comparison in the following
in-depth analysis.

\textbf{Impact of distilling teacher chains.}
Removing teacher-corpus fine-tuning reduces AUC from
0.7814 to 0.7718 and UAUC from 0.6844 to 0.6659.
These results support the downstream value of transferring
curated interest-chain supervision to lightweight generators.
This supervision is designed to help the generators
extract relevant preference cues from heterogeneous evidence
and reduce noise introduced during interest inference.
Two paired examples illustrate how distillation affects
evidence attribution and interest abstraction.

In Fig.~\ref{fig:distillation_cases}(a), three of the four references for the undistilled generator's positive action preference carry non-positive feedback. The distilled generator cites three positively rated films for its musical and comedy preference. The underlined summaries also illustrate a difference in abstraction. The distilled description identifies the action and James Bond themes shared by three non-positive examples, while the undistilled description combines isolated plot details.

In Fig.~\ref{fig:distillation_cases}(b), both generators cite the same three films. The undistilled summary introduces heavy plots and crime, which the displayed semantic cues do not support. The distilled summary stays closer to the romance, comedy, and drama cues. The two cases illustrate how errors can arise both in selecting evidence for a preference and in generalizing from the selected items.

\begin{figure}[!t]
    \centering
    \includegraphics[width=.89\linewidth]{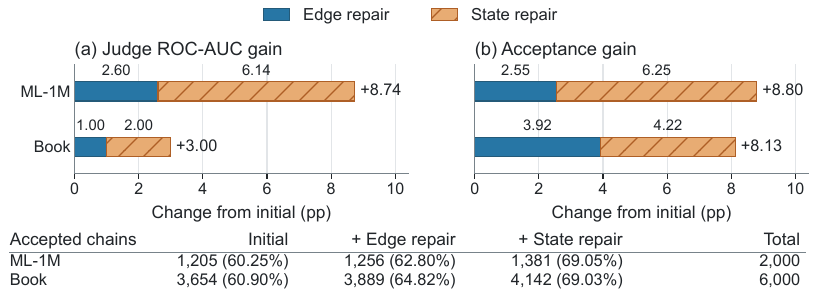}
    \caption{Effects of local chain refinement during teacher-corpus construction.
    Bars decompose gains in (a) Judge ROC-AUC and
    (b) corpus acceptance into edge and state repair.
    Counts and acceptance rates are shown for each stage.}
    \label{fig:local_repair}
    \Description{After edge and state repair, acceptance rises from 60.25 to 69.05 percent on ML-1M and from 60.90 to 69.03 percent on Book.}
\end{figure}

\textbf{Effectiveness of local chain refinement.}
We further examine how local repair contributes to
supervision construction. As shown in
Fig.~\ref{fig:local_repair}, the procedure first attempts
edge replacements, then considers state replacements
and regenerates adjacent edges when necessary.
We report ROC-AUC for the Judge's binary predictions
and the fraction of training examples yielding an accepted
chain. Acceptance additionally requires a valid output.

After edge and state refinement, Judge ROC-AUC increases
from 0.6025 to 0.6899 on ML-1M and from 0.6376 to 0.6675
on Book.
Corpus acceptance rises from 60.25\% to 69.05\% on ML-1M
and from 60.90\% to 69.03\% on Book, increasing the
accepted chain counts from 1,205 to 1,381 and from
3,654 to 4,142, respectively.
These results show that local repair recovers additional
recommendation-consistent chains from initially rejected
candidates, expanding the supervision available
for interest-chain distillation.

\subsection{In-depth Analysis}
\label{sec:in_depth_analysis}
\subsubsection{Segmentation Analysis under Heterogeneous Behaviors}

To answer RQ3, we compare fixed-count, semantic-only, and
multi-signal segmentation on training histories. We select
one history per eligible user by a deterministic hash, retaining
up to 30 interactions. We compare histories that NICD divides into
at least two segments, holding the number of segments fixed
across methods for each history.
A position is feasible if it occurs in at least one partition
with this count and segment lengths of 4--15 interactions.

\begin{figure}[!t]
    \centering
    \includegraphics[width=.89\linewidth]{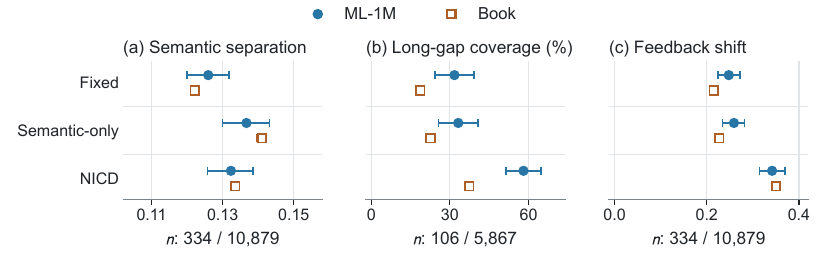}
    \caption{Segmentation characteristics on ML-1M and Book.
    Points denote user-averaged values, and error bars
    indicate 95\% bootstrap confidence intervals. $n$ gives eligible-user
    counts for ML-1M and Book, in that order.}
    \label{fig:segmentation_diagnostics}
    \Description{Semantic-only segmentation has the greatest semantic separation. Multi-signal segmentation captures more long gaps and larger feedback changes on both datasets.}
\end{figure}

Fig.~\ref{fig:segmentation_diagnostics} reports the mean cosine
distance between adjacent segment centroids, the fraction of
feasible long gaps selected as boundaries, and the mean
$q_{\mathrm{fb}}(b)$ at selected boundaries. We calibrate
thresholds on a deterministic 60\% subset of users in each
dataset. Long gaps reach the 75th percentile of positive gaps
at feasible positions in that subset. We average each metric
equally over eligible users and use 2,000 paired user-level
bootstrap resamples for pointwise 95\% intervals.

Semantic-only segmentation yields the greatest semantic
separation. NICD improves on fixed-count segmentation from
0.1260 to 0.1323 on ML-1M and from 0.1222 to 0.1335 on Book.
Relative to semantic-only segmentation, NICD increases long-gap
coverage by 24.91 and 14.73 percentage points, respectively.
Mean feedback shift rises from 0.2590 to 0.3417 on ML-1M
and from 0.2269 to 0.3503 on Book.

\begin{figure}[t]
    \centering
    \includegraphics[width=.89\linewidth]{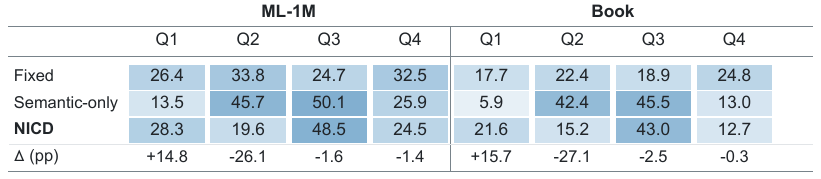}
    \caption{User-averaged boundary selection rates (\%)
    under temporal--semantic conditions.
    Q1: long gap, low semantic divergence; Q2: short gap,
    high semantic divergence; Q3: both high; Q4: both low.
    $\Delta$ is the difference between NICD and semantic-only
    segmentation in percentage points.}
    \label{fig:boundary_selection}
    \Description{The heatmaps compare fixed, semantic-only, and multi-signal segmentation. Multi-signal segmentation selects more boundaries when time gaps are large but semantic variation is low.}
\end{figure}

Fig.~\ref{fig:boundary_selection} examines temporal--semantic mismatch at individual feasible positions, complementing the user-level analysis in Section~\ref{sec:overall_performance}. We use the lower and upper
quartiles of each signal at feasible calibration positions
and require a positive gap for the upper time tail.
For each condition, we average the fraction of matching
positions selected as boundaries over users with at least
one such position.

When time gaps are large but semantic variation is low (Q1),
NICD selects boundaries more often than semantic-only
segmentation. The differences are 14.76 percentage points
on ML-1M (95\% CI $[6.42,24.14]$) and 15.68 on Book
($[14.28,17.23]$). When time gaps are small but semantic
variation is high (Q2), NICD selects boundaries less often
by 26.09 and 27.15 points, respectively. Thus, the largest
changes in boundary selection occur when the two cues disagree.

The Q1 and Q2 differences retain their signs in three checks:
restricting the analysis to histories with multiple feasible
partitions, excluding calibration
users, and sampling up to three histories per user. In the last
check, we pool matching positions within each user before
averaging across users.

\subsubsection{Recommendation Performance under Different Segmentation Strategies}

We next examine recommendation performance on ML-1M using
UAUC to assess within-user preference discrimination.
We compare semantic-only, temporal-only, uniform, and
multi-signal segmentation. The fixed-count variant in
Table~\ref{tab:ablation_performance} uses a fixed number of
interactions per window. Uniform segmentation instead divides
each history evenly into $K_u$ segments, where $K_u$ is the number chosen by NICD.
Matching $K_u$ lets us assess whether adapting boundary
positions to behavioral evidence improves ranking at the
same level of segmentation granularity.

For uniform segmentation, we rebuild the teacher corpus
and retrain both the generators and the recommender.
For semantic-only and temporal-only segmentation, we retain
the original generators and retrain the recommender using
chains constructed from the corresponding segments.

\begin{table}[t]
    \centering
    \caption{UAUC comparison of segmentation strategies on ML-1M.
    Gaps use the scores before rounding the baselines to four
    decimals (e.g., 0.665850 for Uniform).}
    \label{tab:segmentation_uauc}
    \small
    \setlength{\tabcolsep}{5pt}
    \renewcommand{\arraystretch}{1.00}
    \begin{tabular*}{.76\linewidth}{@{\extracolsep{\fill}}lcc@{}}
        \toprule
        \textbf{Segmentation Strategy}
        & \textbf{UAUC}
        & \textbf{Gap to NICD (pp)} \\
        \midrule
        Semantic-only
        & 0.6698 & 1.46 \\
        Temporal-only
        & 0.6637 & 2.07 \\
        Uniform (Matched $K_u$)
        & 0.6659 & 1.86 \\
        \midrule
        \textbf{NICD}
        & \textbf{0.6844} & -- \\
        \bottomrule
    \end{tabular*}
\end{table}

Table~\ref{tab:segmentation_uauc} reports the results.
Our approach achieves the highest UAUC of 0.6844, exceeding
semantic-only, temporal-only, and uniform segmentation by
1.46, 2.07, and 1.86 percentage points, respectively.
Although semantic-only segmentation achieves higher semantic
separation, its lower UAUC suggests that stronger semantic
separation alone does not necessarily lead to better
personalized recommendation.

The matched-count uniform comparison further supports
the importance of adaptive boundary placement. With
per-user segment counts held constant, our approach
achieves higher UAUC even when the uniform variant
is retrained throughout the pipeline. This suggests
that behaviorally informed boundaries contribute
to recommendation performance beyond the number
of interest stages.

\subsubsection{Contribution of Interest Evolution}

To assess the contribution of cross-stage evolution,
we compare the complete interest chain with a state-only
variant that retains stage-specific interests but excludes
evolution edges. Table~\ref{tab:state_edge_comparison}
reports the results on ML-1M.

Adding evolution edges yields modest improvements across
all four reported metrics, suggesting that explicit
cross-stage evolution cues provide complementary
information beyond stage-specific preference descriptions.

\begin{table}[t]
    \centering
    \caption{Impact of interest evolution modeling on ML-1M.}
    \label{tab:state_edge_comparison}
    \small
    \setlength{\tabcolsep}{4pt}
    \renewcommand{\arraystretch}{1.00}
    \begin{tabular*}{.82\linewidth}
        {@{\extracolsep{\fill}}lcccc@{}}
        \toprule
        \textbf{Method} &
        \textbf{AUC} &
        \textbf{UAUC} &
        \textbf{NDCG@5} &
        \textbf{MAP@5} \\
        \midrule
        State-only
        & 0.7775 & 0.6802 & 0.7710 & 0.4749 \\
        \textbf{State + Edge}
        & \textbf{0.7814} & \textbf{0.6844}
        & \textbf{0.7738} & \textbf{0.4766} \\
        \bottomrule
    \end{tabular*}
\end{table}

\subsubsection{Evidence Support of Generated Interest Chains}

Recommendation gains alone do not establish evidence support.
We therefore compare the distilled generators with
\textit{w/o Chain Distillation}, which uses
Qwen2.5-7B-Instruct without teacher-corpus fine-tuning,
on all 7,331 ML-1M test samples.
Llama-3.1-8B-Instruct, from a different model family
and separate from the Recommendation Judge, assesses
state claims against cited stage-local item descriptions
and edge claims against evidence from both adjacent stages.
For state claims, we retain only cited items matching the
required feedback polarity before assessing semantic support.
Claims with no matching evidence count as unsupported. Edge assessment additionally checks support
for the claimed direction of change. For each node type,
both variants use the same evaluation prompt and
deterministic decoding, with method identities hidden.

\begin{figure}[!t]
    \centering
    \includegraphics[width=.89\linewidth]{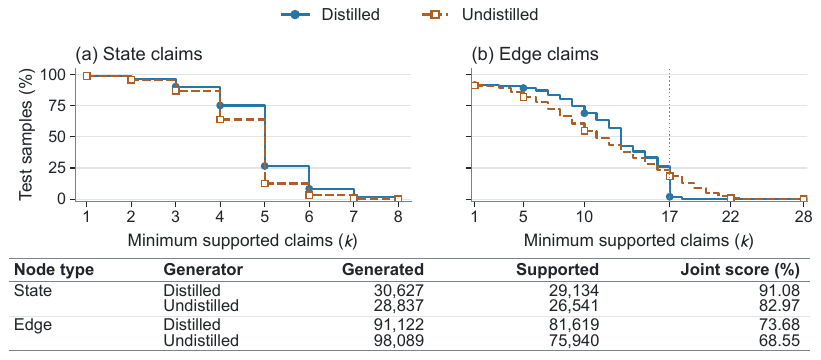}
    \caption{Evidence support of generated state and edge
    claims on the same 7,331 ML-1M test samples.
    The curves show coverage with at least $k$ supported
    claims for (a) states and (b) edges. The table reports
    claim counts and the joint evidence support score.}
    \label{fig:interest_state_evidence_support}
    \Description{Distillation improves the joint score for states and edges. Undistilled edge coverage is higher at thresholds from 17 through 28.}
\end{figure}

Support rate alone may favor sparse outputs, while claim
count alone does not measure grounding. For each node type,
let $n_i^{(m)}$ and $a_i^{(m)}$ denote the generated and
supported claim counts for test sample $i$ under variant $m$.
We define the joint evidence support score as
\begin{equation}
    J^{(m)}
    =
    \frac{\sum_{i=1}^{N} a_i^{(m)}}
         {\sum_{i=1}^{N}
          \max\{1,n_i^{(\mathrm{D})},n_i^{(\mathrm{A})}\}},
    \label{eq:joint_evidence_support}
\end{equation}
where $N=7{,}331$ for the full test set, and $\mathrm{D}$ and $\mathrm{A}$
denote the distilled and ablated variants.
Within each node type, both variants share a denominator
based on their per-sample maximum claim counts, with
a minimum contribution of one per sample.
Unsuccessful generation contributes zero supported claims.
Claims with missing evidence or invalid assessment outputs
are conservatively counted as unsupported. We also report test-sample coverage
with at least $k$ supported claims.
Fig.~\ref{fig:interest_state_evidence_support}
presents both measures.

Distillation raises the joint score from 82.97\% to 91.08\%
for state claims and from 68.55\% to 73.68\% for edge claims.
State coverage at $k=4$ increases from 63.91\% to 75.21\%.
For edge nodes, distillation yields more supported claims
overall (81,619 vs.\ 75,940), with coverage at $k=10$
increasing from 54.77\% to 68.99\%.
The undistilled variant has higher coverage at $17\leq k\leq28$,
showing that the coverage gains are not uniform across
thresholds. Together, the state and edge results support the value
of teacher supervision in improving evidence-grounded
interest-chain generation.

\textbf{Feedback attribution under conflicting evidence.}
Semantically similar items may receive opposite feedback
because users favor different aspects of their content.
Such differences provide useful preference information,
yet a generator that relies heavily on semantic commonality
may overlook feedback polarity and attribute evidence to
the wrong interest. Fig.~\ref{fig:distillation_cases}(a)
illustrates this error. We further examine whether
teacher distillation helps preserve feedback distinctions
as conflicts among semantically similar items become
more frequent.

We compare both generators on the same ML-1M histories.
For each test target, we measure conflict as the fraction
of opposite-polarity pairs among the top 25\% of historical
item pairs by semantic similarity, using the definition of
$C_u$ in Section~\ref{sec:overall_performance}. We divide the 7,227
examples with at least two prior interactions into six groups
using conflict-rate sextiles estimated from the histories
preceding each user's first ML-1M validation target.
Within each group, we recompute joint support
(Eq.~\eqref{eq:joint_evidence_support}) for states and edges.
To capture errors that polarity filtering would hide, we inspect state
citations before filtering and report the fraction
whose titles appear in the cited stage only with feedback
opposite to the claim.

\begin{figure}[!t]
    \centering
    \includegraphics[width=.89\linewidth]{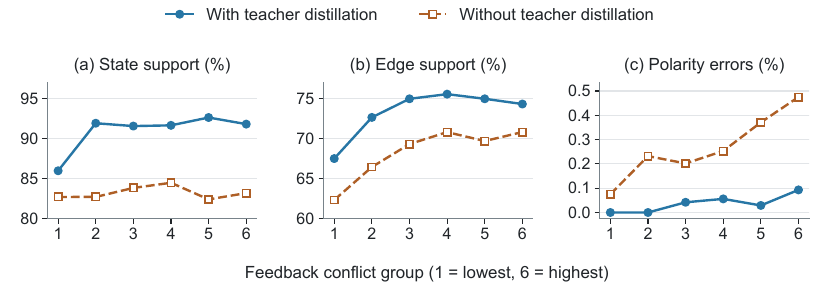}
    \caption{Evidence support and attribution errors on ML-1M,
    from lowest to highest feedback conflict. Panels (a) and (b)
    report joint support for state and edge claims. Panel (c)
    reports the share of state citations with opposite polarity
    (lower is better).}
    \label{fig:conflict_audit}
    \Description{In each of six feedback conflict groups, the
    distilled generators have higher state and edge support
    and a lower rate of opposite-polarity citations.}
\end{figure}

In Fig.~\ref{fig:conflict_audit}(c), the undistilled generator
cites items with the wrong polarity in 0.075\% of citations
in the lowest-conflict group and 0.475\% in the highest.
The distilled generator keeps this rate below 0.1\% in all
six groups. In the highest-conflict group, its rate is
0.093\%, a reduction of 0.382 percentage points
(95\% paired user-level bootstrap interval $[0.092,0.696]$).
The largest absolute reduction thus occurs where similar
items most frequently receive opposite feedback.

\begin{samepage}
These citation errors are rare. Panels (a) and (b) of
Fig.~\ref{fig:conflict_audit} address
the broader question of how many claims the evidence supports
against a shared claim budget. The distilled generators
score higher in all six groups. In the highest-conflict
group, joint support rises from 83.19\% to 91.80\% for
states and from 70.81\% to 74.31\% for edges. The combination of higher joint support and fewer polarity errors suggests that distillation
helps distinguish attributes shared by similar items from
preferences supported by the user's feedback.
\end{samepage}

\subsection{Efficiency and Interpretability Analysis}
\label{sec:efficiency_interpretability}

\textbf{Generation efficiency.}
For RQ4, we measure throughput and time savings on ML-1M.
From 2,000 examples, 1,381 accepted chains supervise two 7B generators.
Across splits, 94,041 state tasks take 2.39 hours (10.91 tasks/s).
Test edges reach 4.76 tasks/s. States and edges jointly support
7,257 chain-enhanced test inputs. In Table~\ref{tab:student_efficiency},
\emph{Valid} counts outputs passing generation checks.

The 72B-AWQ teacher and BF16 students share 32 test inputs per task,
prompts, batch size 16, and token limits on one H100.
Edge endpoints and schemas are fixed. All times exclude initialization.
Table~\ref{tab:paired_generation_efficiency} averages two post-warm-up
runs with untruncated outputs of varying lengths, excluding assessment,
repair, and recommendation scoring. Students cut generation time by
83.28\% for states and 78.55\% for edges, enabling dataset-wide
generation without repeated teacher assessment or repair.
\begin{table}[!htb]
\begin{minipage}[t]{.49\linewidth}

    \centering
    \caption{Student generation efficiency on ML-1M.}
    \label{tab:student_efficiency}
    \footnotesize
    \setlength{\tabcolsep}{2pt}
    \renewcommand{\arraystretch}{1.10}
    \begin{tabular*}{\linewidth}
        {@{\extracolsep{\fill}}lrrr@{}}
        \toprule
        \textbf{Generation} & \textbf{Tasks} &
        \textbf{Valid} & \textbf{Time (min)} \\
        \midrule
        State (Train) & 60,222 & 60,220 & 89.23 \\
        State (Valid) & 19,780 & 19,779 & 31.72 \\
        State (Test)  & 14,039 & 14,032 & 22.73 \\
        Edge (Test)   & 6,766  & 6,764  & 23.70 \\
        \bottomrule
    \end{tabular*}
\end{minipage}\hfill
\begin{minipage}[t]{.49\linewidth}

    \centering
    \caption{Paired timings on ML-1M (32 tasks each).}
    \label{tab:paired_generation_efficiency}
    \footnotesize
    \setlength{\tabcolsep}{2pt}
    \renewcommand{\arraystretch}{1.08}
    \begin{tabular*}{\linewidth}{@{\extracolsep{\fill}}lrrr@{}}
        \toprule
        \textbf{Task} &
        \textbf{Teacher (s)} &
        \textbf{Student (s)} &
        \textbf{Time Saved (\%)} \\
        \midrule
        State & 83.17 & 13.90 & 83.28 \\
        Edge  & 53.73 & 11.52 & 78.55 \\
        \bottomrule
    \end{tabular*}
\end{minipage}
\end{table}

\begin{figure}[!t]
    \centering
    \begingroup
    \setlength{\unitlength}{\dimexpr\linewidth/1000\relax}%
    \setlength{\fboxsep}{0.65pt}%
    \newcommand{\targetlabel}[1]{\colorbox{white}{\sffamily\bfseries\fontsize{6}{7}\selectfont Target aligns with #1}}%
    \begin{picture}(1000,330)
      \put(0,0){\includegraphics[width=1000\unitlength,trim=10bp 7bp 34bp 0bp,clip]{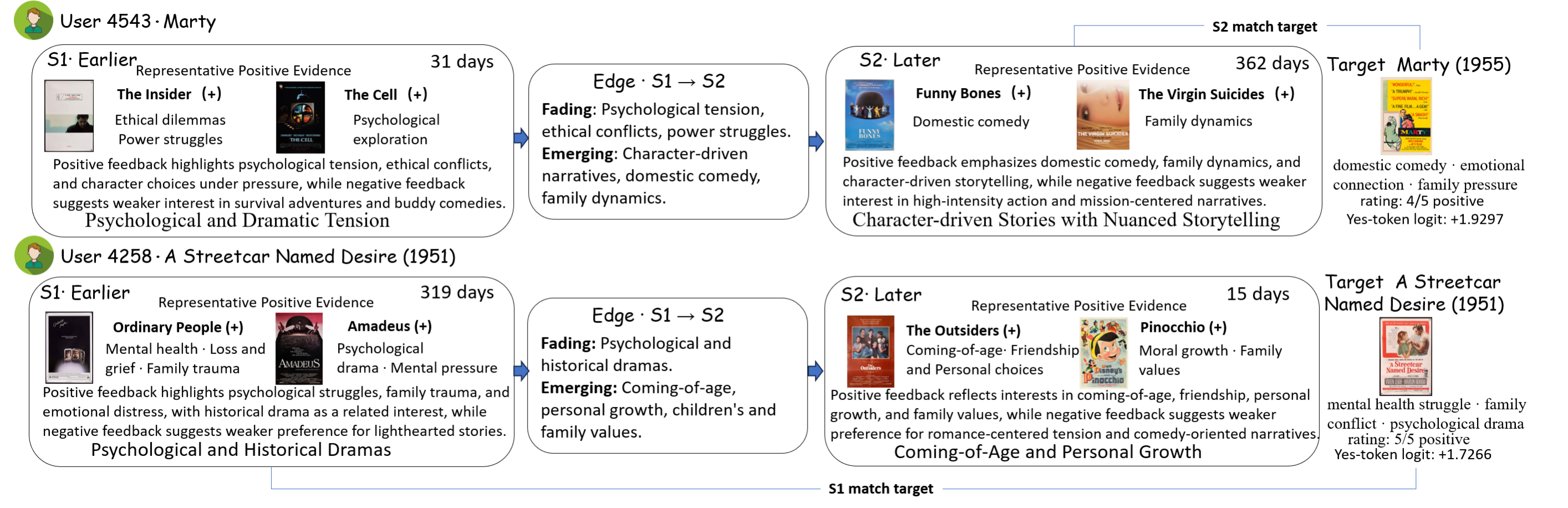}}
      \put(827,312){\makebox(0,0){\targetlabel{S2}}}
      \put(591,7){\makebox(0,0){\targetlabel{S1}}}
    \end{picture}%
    \endgroup\par
    \caption{Case studies illustrating target alignment with
different stages of the interest chain.
For User 4543, the target aligns with later-stage
domestic-comedy cues (S2); for User 4258, it aligns
with earlier-stage psychological-drama cues (S1).
The examples show how stage-specific evidence and
evolution edges retain both recent and historical
preference information.}
    \label{fig:case_study}
    \Description{The target Marty matches the later domestic-comedy cues for User 4543. A Streetcar Named Desire matches earlier psychological-drama cues for User 4258.}
\end{figure}

\textbf{Case study.}
Two ML-1M test cases illustrate how target items can align
with preferences from different stages of a user's history.
In Fig.~\ref{fig:case_study}, the target aligns with the later
stage (S2) for User 4543 and the earlier stage (S1) for User 4258.

\noindent\textbf{Case 1: Later-stage Alignment.}
For User 4543, positive feedback on \textit{The Cell} and \textit{The Insider} supports psychological and dramatic tension in S1. Later interactions with \textit{Funny Bones} and \textit{The Virgin Suicides} emphasize domestic comedy and family dynamics. The generated edge describes this difference in emphasis,
connecting the stage-specific states through emerging
and fading cues. The target, \textit{Marty}, directly matches the emerging domestic-comedy cue and receives a positive rating of $4/5$. This case demonstrates how the chain exposes an interpretable connection from concrete interactions through stage interests and evolution cues to the target.

\noindent\textbf{Case 2: Earlier-stage Alignment.}
For User 4258, \textit{Ordinary People} and \textit{Amadeus} support psychological-drama interests in S1, while S2 emphasizes coming-of-age experiences and family values. Although the edge marks psychological dramas as fading, the target, \textit{A Streetcar Named Desire}, aligns more directly with S1 through mental health struggles and family conflict, and receives a positive rating of $5/5$. Preserving the earlier state keeps these relevant preferences accessible alongside later interests, allowing the chain to represent evolving emphasis without discarding historical evidence.

\noindent\textbf{Discussion.}
These cases highlight three advantages:
traceable preference evidence, explicit cross-stage
relations, and the preservation of preferences
across multiple temporal stages. They illustrate
how target relevance can be interpreted through
both interest evolution and historical preference
retention. The displayed relations summarize
the stored evolution edges, while positive
emerging cues are included in the evaluated
recommendation input.

\section{Conclusion}
\label{sec:conclusion}

Understanding evolving user preferences is essential
for personalized recommendation. We presented an
evidence-grounded framework that organizes heterogeneous
interactions into stages and explicitly models interest
states and their evolution. Teacher-guided assessment
and local repair curate supervision for lightweight
generators, enabling efficient interest-chain construction.
Experiments on MovieLens-1M and Amazon-Book demonstrate
improved recommendation performance, while evidence-support
analyses show the benefits of distillation.
Nevertheless, residual behavioral heterogeneity,
ambiguous evidence, and unsupported inferences
remain challenges to interest-chain reliability.
Future work will explore finer-grained evidence
profiling and more robust reasoning verification
to further reduce noise in interest-chain construction.
\FloatBarrier

\section*{AI-Generated Content Acknowledgment.}
The authors acknowledge the use of AI-assisted tools for
manuscript language refinement and code review, and
Qwen2.5-7B for data preprocessing. All models used for
data processing and inference were deployed locally in
an offline environment without third-party APIs,
preventing external data transmission. All AI-assisted
outputs were reviewed and verified by the authors.

\section{Acknowledgments}
This work was in part supported by Beijing Natural Science Foundation under No.4264100 and Inner Mongolia Autonomous Region Key R\&D and Achievement Transformation Program Project No.2026YFHH0009. 

\bibliographystyle{ACM-Reference-Format}
\bibliography{references}
\end{document}